\documentclass[10pt,twocolumn,letterpaper]{article}
\usepackage[T1]{fontenc}
\usepackage[pagenumbers]{cvpr}
\usepackage{mathtools}
\usepackage{array}
\usepackage{multirow}
\usepackage{placeins}
\newcommand{\method}{BasisMerge\xspace}

\newcommand{\ind}{\mathbf{1}}
\newcommand{\norm}[1]{\left\lVert#1\right\rVert}
\newcommand{\frob}[1]{\norm{#1}_{F}}
\DeclareMathOperator{\diag}{diag}
\DeclareMathOperator{\rank}{rank}
\DeclareMathOperator{\Top}{Top}
\DeclareMathOperator*{\argmin}{arg\,min}
\DeclareMathOperator*{\argmax}{arg\,max}

\definecolor{cvprblue}{rgb}{0.21,0.49,0.74}
\usepackage[pagebackref,breaklinks,colorlinks,allcolors=cvprblue]{hyperref}
\def\confName{CVPR}
\def\confYear{2027}
\title{\method{}: Continual Merging of Vision-Language-Action Policies\\
with Protected Singular Subspaces}
\author{%
  Weidong Wang$^{1,\dagger}$,
  Yifan Han$^{1,\dagger,\ddagger}$,
  Ruojiang Bai$^{1}$,
  Lu Yin$^{2}$,
  Hanqing Wang$^{3}$,\\[2pt]
  Weiyu Guo$^{4}$,
  Qianyi Cai$^{3}$,
  Keyu Zhu$^{1}$,
  Weiqing Shen$^{1}$,
  Wenzhao Lian$^{1,*}$\\[5pt]
  {\small $^{1}$\,Shanghai Jiao Tong University,
  $^{2}$\,Xiamen University}\\
  {\small $^{3}$\,The Hong Kong University of Science and Technology (Guangzhou),
  $^{4}$\,The Hong Kong University of Science and Technology}\\[3pt]
  {\small $^{\dagger}$\,Equal contribution \quad
  $^{\ddagger}$\,Project leader \quad
  $^{*}$\,Corresponding author}\\[4pt]
  {\normalsize \url{https://basismerge.github.io/}}
}
\begin{document}
\maketitle
\begin{abstract}
Merging multi-task vision-language-action (VLA) policies adapted from a common base lets a robot acquire new skills without jointly retraining its backbone on earlier demonstrations. Under a fixed rank budget, however, each new update can displace directions that earlier policies rely on. Even when a direction is preserved, the shared backbone's response along it may already differ from the response an earlier action head was trained to use. We propose BasisMerge, a framework that uses the accumulated update as the reference for merging and each source update as the reference for execution. During merging, BasisMerge protects the dominant left and right singular subspaces of the accumulated update. For these fixed subspaces, we derive the compatible residual that minimizes Frobenius reconstruction error within the remaining rank budget. To construct each execution branch, we use the source update's right singular vectors as input directions and retain the shared response wherever its weighted reconstruction cost is lower than the cost of suppressing it. A prototype router selects the resulting branch from the initial images and instruction. Extensive evaluations on LIBERO, LIBERO-Plus, RoboTwin 2.0, and real-world multi-task manipulation demonstrate that BasisMerge integrates skills into a shared weight update while maintaining strong performance across tasks, embodiments, and environments.
\end{abstract}

\begin{figure*}[!t]
    \centering
    \includegraphics[width=\textwidth]{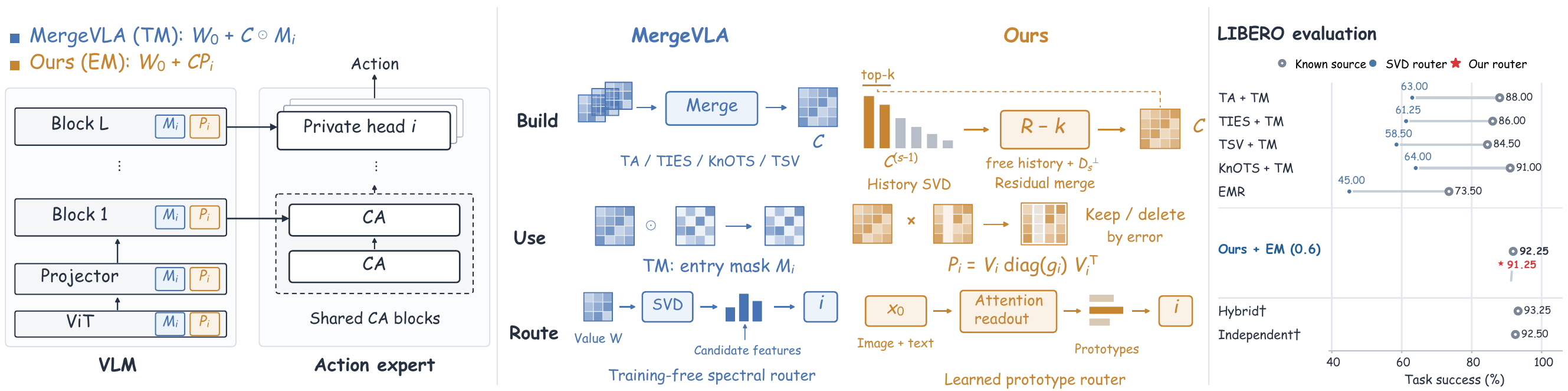}
    \caption{\textbf{BasisMerge compared with MergeVLA.}
    \textbf{Left:} Shared backbone and source-specific action heads.
    \textbf{Center:} BasisMerge protects the accumulated update's dominant
    singular subspaces during merging and selects shared responses in each
    source update's right singular basis during execution. A prototype router
    selects the branch from images and instructions.
    \textbf{Right:} Raw LIBERO task success over 400 episodes per condition.
    Known source supplies the branch identity; references marked with
    $\dagger$ retain separate source VLMs.}
    \label{fig:teaser}
    \vspace{-10pt}
\end{figure*}

\section{Introduction}
\label{sec:intro}

Vision-language-action (VLA) models learn robot manipulation from visual observations, language instructions, and demonstrations~\cite{kim2024openvla}. 
As robots encounter new tasks, their policies must acquire additional skills without losing the ability to follow previously learned instructions~\cite{liu2023libero}.
A naive solution is to pool demonstrations from old and new tasks and retrain a joint policy. Although existing methods can effectively identify informative samples for restoring model capabilities~\cite{liu2026same}, maintaining and repeatedly accessing an ever-growing dataset still incurs substantial time and storage overhead. Alternatively, maintaining a separate full policy for each new skill collection avoids joint retraining but duplicates the backbone.

Model merging offers an alternative by integrating separately learned adaptations into a shared backbone~\cite{ilharco2023editing,yadav2023ties}, which allows multi-task policies adapted from a common pretrained VLA to contribute their weight updates to a single model. Low-rank adaptation (LoRA) exposes these changes as explicit low-rank updates~\cite{hu2022lora}. For VLA policies, MergeVLA~\cite{fu2026mergevla} combines a masked shared backbone with source-specific action heads to access skills from different source policies. However, in a continual setting, policies arrive sequentially, and each update changes the shared representation used by earlier action branches. 

This raises two questions: \emph{(1) How can sequential policy updates be merged under a fixed rank budget for each adapted matrix while preserving historical responses? (2) How can the resulting shared backbone remain compatible with the action branches of earlier sources?} 
The first question concerns the preservation of historical responses during merging. Adding an incoming update to the accumulated update and truncating the sum can alter or discard singular components that supported earlier policies. Although truncation minimizes the approximation error of the sum, it does not explicitly preserve the previous layer's responses. The merger must therefore decide which historical components to retain and how to accommodate new information within the remaining rank budget. 
The second question concerns compatibility at execution time. Each action head is trained on features from its source backbone but receives features from the accumulated backbone at deployment. Preserving the accumulated model’s response along an input direction does not guarantee compatibility with the source model, as the two responses may already diverge. Continual VLA merging must therefore jointly determine how shared weights evolve and which responses each source branch retains.

We propose \method, which addresses these challenges using two references: the accumulated update for merging and the original source update for execution (Fig.~\ref{fig:teaser}). During merging, the dominant left and right singular vectors of the accumulated update define protected output and input subspaces. We retain their associated singular components and restrict subsequent changes to the complementary subspaces. A truncated SVD then combines the unprotected history with the compatible component of the incoming update within the remaining rank budget. At each insertion, this construction exactly preserves the previous layer's responses on protected inputs and its protected output coordinates for every input.

For execution, we introduce an expert-direction mask (EM) in each source update's right singular basis. Using the source response as the target, EM compares the weighted reconstruction costs of retaining or suppressing the shared response along each input direction. Orthogonality makes these costs separable and yields a closed-form binary selection rule. Whereas the TALL mask (TM) selects individual weight entries~\cite{wang2024localizing}, EM selects complete responses along source input directions. The resulting input projection is paired with the corresponding action layers. A prototype router selects this branch from the initial images and instruction, enabling execution without a supplied source identity.

We evaluate \method on multi-task manipulation in LIBERO~\cite{liu2023libero}, robustness to perturbations in LIBERO-Plus~\cite{fei2025liberoplus}, and cross-embodiment merging in RoboTwin~2.0~\cite{chen2025robotwin}. On a Franka Research~3 robot, we merge four experts trained on two tasks each and evaluate all eight tasks with the source branch specified. These tasks include stacking with a different end effector and long-horizon manipulation in which the robot opens a drawer, grasps an object, and places it inside. \method achieves the highest mean success among the merged policies on the physical robot. Controlled comparisons on LIBERO further isolate the effects of the execution mask and branch selection.
Our contributions are summarized as follows:
\begin{itemize}
    \item We formulate a fixed-rank update rule that accommodates compatible incoming components while exactly preserving the accumulated layer's responses on specified input subspaces and its coordinates in specified output subspaces.
    \item We introduce an expert-direction mask with a closed-form solution to a separable reconstruction objective, together with prototype retrieval of the corresponding action branch from images and instructions.
    \item We evaluate the merged policies with known-source and learned branch selection, and compare directional and element-wise execution masks through task success and active-mask counts.
\end{itemize}
\section{Related Work}
\label{sec:related}

\noindent\textbf{Continual Robot Learning.}
A robot policy that learns tasks in succession must acquire new skills
while retaining those it has already learned~\cite{liu2023libero,liu2026pretrained}.
Skill-based approaches support transfer across manipulation tasks by
discovering reusable behaviors from demonstrations or learning
expandable skill codebooks~\cite{wan2024lotus,xu2026speci}.
Continual adaptation of pretrained policies has also been studied
through task-specific adapters, routed expert libraries, and weight
interpolation~\cite{liu2024tail,romer2026clare,lei2026dmpel,yadav2026retain}.
Experience replay can mitigate forgetting in pretrained VLAs even
with small buffers, yet its effectiveness depends on which
demonstrations are retained~\cite{liu2026pretrained,du2026memoryanchors}.
BasisMerge merges independently fine-tuned multi-task VLA checkpoints
from a common base within a fixed rank budget and pairs each projected
backbone with its source action head.

\noindent\textbf{Sequential Model Merging.}
Model merging in vision and language combines task updates through
parameter-wise aggregation or layerwise spectral
transformations~\cite{ilharco2023editing,yadav2023ties,stoica2025knots,gargiulo2025tsv}.
Sequential methods incorporate new checkpoints through magnitude
selection or orthogonal projection with adaptive
rescaling~\cite{marczak2024magmax,tang2025opcm}. In robotic manipulation,
prior work has consolidated policies trained separately on different
tasks~\cite{wang2024fleetmerge,fu2026mergevla,du2026nestedvla} and used
merging between training stages to retain earlier skills as new
tasks are learned~\cite{yadav2026retain,zhu2026resmerge}.
BasisMerge sequentially merges independently fine-tuned, multi-task
VLA policies, preserving leading singular components of the accumulated
backbone update within a fixed rank budget and using source-specific
projections for execution.

\noindent\textbf{Expert Branches and Routing.}
Closed-loop execution with a merged backbone depends on the
compatibility of its representations with the source-specific action
heads and on selecting the appropriate expert branch at inference.
Individual experts can be approximated from shared weights through
task-specific masks, rescaling, or learned parameter
offsets~\cite{wang2024localizing,huang2024emr,jung2026retex}.
When task identities are unavailable, projection residuals in
task-specific feature subspaces can guide expert
selection~\cite{jung2026retex,son2026sim}. In robot control, routing
can select or mix adapters within a policy~\cite{romer2026clare,lei2026dmpel},
select a task policy from a language instruction~\cite{xie2025ats},
or select a branch of a merged policy from the initial
observation~\cite{fu2026mergevla}. BasisMerge constructs each
branch by selecting backbone responses in the right singular basis
of its source update and uses prototype retrieval to select a branch
at the start of each episode.

\section{Method}
\label{sec:method}
\begin{figure*}[t]
    \centering
    \includegraphics[width=\textwidth]{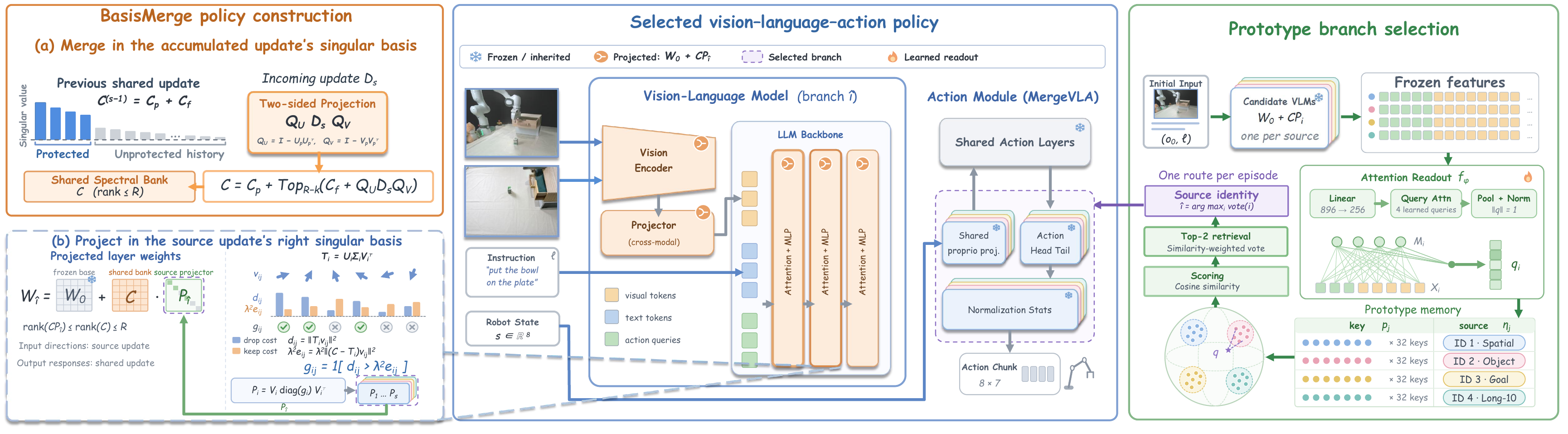}
    \caption{\textbf{BasisMerge overview.} \textbf{(a)} At each insertion, the leading singular components of the accumulated update are preserved. The unprotected history and the compatible part of the incoming update share the remaining rank budget. \textbf{(b)} In each source's right singular basis, a comparison of retention and deletion errors selects the input directions on which its branch applies the shared update. At episode start, the prototype router (right) uses the initial camera views and instruction to select the branch that generates actions (center).}
    \label{fig:basismerge_pipeline}
\vspace{-10pt}
\end{figure*}

\method integrates sequential source policies through two complementary operations: it preserves selected responses of the accumulated model during merging, then selects shared responses compatible with each source policy for execution. Figure~\ref{fig:basismerge_pipeline} summarizes the framework. We define the merging setting, derive the protected update rule, and formulate source-specific execution as directional reconstruction. A prototype router then retrieves the branch to execute from observations and language.

\subsection{Problem Setup}
\label{sec:setup}
We consider a sequence of multi-task VLA policies $\pi_1,\ldots,\pi_s$ adapted from a common pretrained model. Policy $\pi_t$ is trained on a set of manipulation tasks $\mathcal T_t$, and its checkpoint becomes available at stage $t$. The goal is to retain the skills of all source policies with a shared backbone update and source-specific action heads. After the final merge, the robot must perform tasks in $\bigcup_{i=1}^s\mathcal T_i$ given camera observations and a language instruction, without a label identifying the source policy.

For a layer with pretrained weight $W_0\in\mathbb R^{m\times n}$, source $\pi_t$ has weight $W_0+D_t$. LoRA~\cite{hu2022lora} represents this update as $D_t=(\alpha_t/r_t)B_tA_t$, where $r_t$ is the adapter rank and $\alpha_t$ is its scaling parameter. Consolidation combines $D_t$ with the accumulated update $C^{(t-1)}$ without using source demonstrations. Starting from $C^{(0)}=0$, the shared update must satisfy $\rank(C^{(t)})\le R$ at every stage, where $R$ is the rank budget for that layer.

\subsection{Merging with Protected Singular Subspaces}
\label{sec:consolidate}
Directly truncating $C^{(t-1)}+D_s$ can discard historical directions as they compete with the incoming update. We instead reserve the leading singular components before allocating the remaining capacity. A singular value $\sigma_j$ contributes $\sigma_j^2$ to the squared Frobenius norm; we use this energy as a proxy for historical importance. With protection fraction $\rho\in[0,1]$, we retain $k=\min\{\rank(C^{(t-1)}),\lfloor\rho R\rfloor\}$ components. Let $\mathcal P_{t-1}$ be the selected index set. The protected output and input subspaces are
\begin{equation}
U_p = U_{t-1}[:, \mathcal{P}_{t-1}], \qquad
V_p = V_{t-1}[:, \mathcal{P}_{t-1}].
\end{equation}
The protected and flexible components are
\begin{equation}
C_p = U_p\Sigma_pV_p^{\top}, \qquad
C_f = C^{(t-1)} - C_p,
\end{equation}
We seek a new free component $Z$ that approximates $C_f+D_s$ without changing either protected response. With remaining budget $q=R-k$, this gives
\begin{equation}
 \begin{aligned}
&Z^\star\in\argmin_Z\;\frob{C_f+D_s-Z}^2\\
&\mathrm{s.t.}\;ZV_p=0,\quad U_p^\top Z=0,\quad\rank(Z)\le q .
 \end{aligned}
 \label{eq:residual-fit}
\end{equation}
The first constraint excludes changes to protected input responses; the second excludes changes to protected output coordinates. Let $Q_U=I-U_pU_p^\top$ and $Q_V=I-V_pV_p^\top$. Two-sided projection removes the part of $D_s$ that violates these constraints. Since $C_f$ already lies in the complementary subspaces, the best rank-$q$ approximation yields the closed-form update
\begin{equation}
 \begin{aligned}
 Z^\star &= Top_q(C_f + Q_UD_tQ_V),\\
 C^{(t)} &= C_p+Z^\star,
 \end{aligned}
 \label{eq:bankupdate}
\end{equation}
where $\Top_q$ retains the leading $q$ singular components. The excluded component contributes a constant error in Eq.~\eqref{eq:residual-fit}. The protected component bypasses recompression, while the unprotected history and compatible incoming update share the free capacity.

This construction ensures $\rank(C^{(s)})\le R$ and satisfies two exact preservation identities:
\begin{equation}
 \begin{aligned}
 C^{(t)}V_p &= C^{(t-1)}V_p,\\
 U_p^\top C^{(t)} &= U_p^\top C^{(t-1)} .
 \end{aligned}
 \label{eq:protected-responses}
\end{equation}
These identities preserve the pre-insertion layer's responses to protected inputs and its protected output coordinates for any input. They concern the bank immediately before insertion; spectral energy does not directly measure task utility. For an empty bank, $k=0$ and the rule reduces to $\Top_R(D_s)$. We use $\rho=0.125$, with $R=64$ in the backbones and $R=128$ in the vision-language projector. Appendix~\ref{app:protected} provides the proof.

\subsection{Source-Referenced Directional Reconstruction}
\label{sec:mask}
Although we preserve the dominant directions of the accumulated update, the shared responses along these direction may not align with the requirements of every task. They may even conflict with task-specific behavior, potentially degrading performance. We therefore construct an \emph{expert-direction mask} (EM) using $D_i$ as the reconstruction target after finishing sequential merging.

Fix $C=C^{(s)}$ and let $D_i=U_i\Sigma_iV_i^\top$ be the complete thin SVD, with $V_i=[v_{i1},\ldots,v_{ip}]$ and $p=\min(m,n)$. A binary mask $g_i\in\{0,1\}^p$ defines the input projector and the corresponding branch
\begin{equation}
P_i=V_i\diag(g_i)V_i^\top,\qquad
W_i=W_0+CP_i.
\end{equation}
Along $v_{ij}$, suppressing the shared update gives zero additional response, whereas retaining it gives $Cv_{ij}$. Relative to the source target, their costs are
\begin{equation}
 d_{ij}=\norm{D_iv_{ij}}_2^2,\qquad
 e_{ij}=\norm{(C-D_i)v_{ij}}_2^2 .
 \label{eq:directionerrors}
\end{equation}
With a response threshold $\lambda\ge0$, we balance the loss from suppressing source responses against the mismatch of retained responses through
\begin{equation}
 \begin{aligned}
 J_\lambda(g_i)
 &=\frob{D_i(I-P_i)}^2+\lambda^2\frob{(C-D_i)P_i}^2\\
 &=\sum_{j=1}^{p}\big[(1-g_{ij})d_{ij}+\lambda^2g_{ij}e_{ij}\big].
 \end{aligned}
 \label{eq:direction-objective}
\end{equation}
The equality follows from orthogonality of the input directions and $D_i(I-V_iV_i^\top)=0$, even when the output responses $Cv_{ij}$ are not orthogonal. Each binary decision is therefore independent, giving
\begin{equation}
 \begin{aligned}
 g_{ij}^\star &=\ind[d_{ij}>\lambda^2e_{ij}],\\
 P_i &=V_i\diag(g_i^\star)V_i^\top,\\
 W_i^{(s)}&=W_0+C^{(s)}P_i .
 \end{aligned}
 \label{eq:masked}
\end{equation}
The parameter $\lambda$ controls the trade-off between suppressing source responses and retaining mismatched shared responses. A smaller $\lambda$ admits more directions by discounting their retained mismatch. We use $\lambda=0.6$ in the primary experiments (Fig.~\ref{fig:threshold_sensitivity}). Appendix~\ref{app:binary} derives the decomposition and its reconstruction bound.

Whereas TALL-mask~\cite{wang2024localizing} stores a full element-wise binary mask for each source, EM stores a direction-selection vector $g_i^\star$ and a projected rightfactor $R_i = P_i V_C$. The factors $U_C$ and $\Sigma_C$ are shared across sources This provides a compact representation of source-specific updates while preserving their low-rank structure. Detailed element counts and storage comparisons are provided in Appendix~\ref{app:em-tm}.

\subsection{Retrieving and Executing a Source Branch}
\label{sec:router}
Source $i$ pairs the projected backbone in Eq.~\eqref{eq:masked} with its private action layers and normalization statistics. MergeVLA~\cite{fu2026mergevla} found that averaging early action blocks preserves more task performance than averaging the final blocks. This observation motivates our choice of source-specific heads. We average the remaining action layers, action queries, and proprioceptive projectors across sources. Each branch remains conditioned on language and supports all tasks of its source.

At episode initialization, every candidate backbone processes the initial camera views and instruction. A learned attention readout pools its frozen visual and action-query features into a unit query $q_i$. We train the readouts with source-labeled demonstrations and cluster each source's training queries into unit prototypes. Prototype $p_j$ carries source label $\eta_j$ and is scored against the query from that source. Let $\mathcal N_2$ index the two highest scores across all prototypes. The selected branch is
\begin{equation}
 \begin{aligned}
 s_j&=q_{\eta_j}^\top p_j/\tau,\\
 \hat\imath&=\argmax_i\sum_{j\in\mathcal N_2}\exp(s_j)\ind[\eta_j=i],
 \end{aligned}
 \label{eq:source-retrieval}
\end{equation}
where $\tau>0$ is the temperature. Normalizing the two weights gives the same selection. We cache $\hat\imath$ for the episode; its branch generates subsequent actions from fresh observations and the instruction. The reported router is fitted after the final insertion, with 32 prototypes per source. This demonstration-based fitting is separate from the parameter-only merge. Readout architecture, training, and initialization cost are detailed in Appendix~\ref{app:em-tm}.

\begingroup
\definecolor{BMExpRef}{HTML}{EEEEEE}
\definecolor{BMExpOurs}{HTML}{E8F3FC}
\captionsetup[table]{position=top,skip=5pt}
\raggedbottom
\makeatletter
\newcommand{\BMExpShade}[1]{%
  \rlap{\color{#1}%
    \vrule width\linewidth height\ht\@arstrutbox depth\dp\@arstrutbox}%
}
\makeatother

\section{Experiments}
\label{sec:experiments}

\subsection{Experimental Setup}

\paragraph{Benchmarks.}
On \textbf{LIBERO}~\cite{liu2023libero}, each source policy is adapted from the same pretrained model on the ten tasks of one suite. Spatial, Object, and Goal vary the spatial relations, target objects, and task goals, respectively. Long-10 requires the robot to complete longer sequences of actions. We merge the four policies in this order and evaluate the final policy on all 40 tasks. To test robustness, we evaluate the LIBERO policies and their routers on \textbf{LIBERO-Plus}~\cite{fei2025liberoplus} using their original weights. Its seven perturbation categories vary background textures, camera viewpoints, instructions, lighting, object layouts, robot initial states, and sensor noise.
On \textbf{RoboTwin~2.0}~\cite{chen2025robotwin}, we hold the bimanual task \emph{Place Container Plate} fixed and vary the embodiment. We merge one policy from each of three platforms, Aloha-Agilex, ARX-X5, and Piper, and evaluate the merged policy on all three. On \textbf{the physical Franka Research~3 arm}, we first train a shared base policy on eight tasks. From this checkpoint, we train four experts for pick-and-place, pushing, stacking, and long-horizon drawer manipulation. Each expert learns two new tasks with different target objects. The stacking expert uses a different end effector on the same arm. The drawer tasks require opening the drawer before grasping and placing the target object inside.

\paragraph{Baselines.}
All methods merge the same source checkpoints. MergeVLA~\cite{fu2026mergevla} found that early action layers can be shared across policies while later layers are more specialized. We therefore retain a separate action head per source. On LIBERO, TA~\cite{ilharco2023editing}, TIES~\cite{yadav2023ties}, KnOTS~\cite{stoica2025knots}, and TSV~\cite{gargiulo2025tsv} use the element-wise TALL mask~\cite{wang2024localizing}. We use TA for Task Arithmetic and TM for the TALL mask. EMR~\cite{huang2024emr} uses its own mask and rescaling factors. We compare against TA, TIES, and TSV on the other benchmarks. Unmerged experts provide a reference on their own tasks.

\paragraph{Implementation details.}
Table subscripts denote the merging algorithm for MergeVLA and the execution mask for \method. We evaluate \method with TM or the expert-direction mask, EM. With a known source, we supply the correct branch. For autonomous selection, MergeVLA uses its test-time task router and \method uses prototype retrieval. Additional controls equip MergeVLA baselines with the same prototype-retrieval procedure while retaining their merged weights, execution masks, and source action heads. Appendix~\ref{app:construction} gives the layer rank budgets, the fraction reserved for historical directions, and the mask thresholds. For LIBERO, Appendices~\ref{app:router-data} and~\ref{app:router-memory} describe how the prototypes are built and how their scores determine the selected branch.

\paragraph{Evaluation metrics.}
We report task success and, for autonomous selection, the fraction of episodes in which the router selects the correct source. Appendix~\ref{app:em-tm} gives the rollout settings. On LIBERO-Plus, we first average the four suite success rates equally within each perturbation category, then average the seven category scores equally. Appendix~\ref{app:plus-protocol} gives the formula and the variant counts for every suite--category group. On RoboTwin, we report the mean across the three platforms. On Franka, we supply the correct branch to every policy, run 20 trials on each of the eight expert tasks, and report the mean across tasks.

\subsection{Results on LIBERO}

\begin{table*}[t]
\centering
\caption{\textbf{Task success on the four LIBERO suites.} Known source supplies the correct branch; autonomous selection uses the router named in each row. All success rates are percentages. Gray rows retain the original source backbones. Bold marks the best merged result in each column, including ties; dashes denote unreported results.}
\label{tab:known_learned_400}
\small
\renewcommand{\arraystretch}{1.08}
\setlength{\tabcolsep}{2pt}
\begin{tabular*}{\textwidth}{@{\extracolsep{\fill}}lrrrrr lrrrrr@{}}
\toprule
 & \multicolumn{5}{c}{\textbf{Known source}} & \multicolumn{6}{c}{\textbf{Autonomous selection}}\\
\cmidrule(lr){2-6}\cmidrule(l){7-12}
\textbf{Policy} & Spatial & Object & Goal & Long-10 & \textbf{Mean} & \textbf{Router} & Spatial & Object & Goal & Long-10 & \textbf{Mean}\\
\midrule
\BMExpShade{BMExpRef}%
Unmerged source & 98 & 99 & 93 & 80 & 92.50 & \multicolumn{6}{c}{---}\\
\BMExpShade{BMExpRef}%
Hybrid (source VLMs) & 97 & 98 & 97 & 81 & 93.25 & \multicolumn{6}{c}{---}\\
\midrule
MergeVLA\textsubscript{TA} & 93 & 99 & 89 & 71 & 88.00 & MergeVLA & 48 & 99 & 54 & 51 & 63.00\\
MergeVLA\textsubscript{TIES} & 91 & 99 & 93 & 61 & 86.00 & MergeVLA & 51 & 92 & 44 & 58 & 61.25\\
MergeVLA\textsubscript{TSV} & 83 & 99 & 87 & 69 & 84.50 & MergeVLA & 44 & 99 & 43 & 48 & 58.50\\
MergeVLA\textsubscript{KnOTS} & 94 & \textbf{100} & \textbf{95} & 75 & 91.00 & MergeVLA & 47 & \textbf{100} & 54 & 55 & 64.00\\
MergeVLA\textsubscript{EMR} & 54 & 99 & 80 & 61 & 73.50 & MergeVLA & 9 & 99 & 19 & 53 & 45.00\\
\midrule
\BMExpShade{BMExpOurs}%
\method{}\textsubscript{TM} & 94 & 98 & 94 & \textbf{82} & 92.00 & Prototype & 93 & 98 & \textbf{91} & \textbf{82} & 91.00\\
\BMExpShade{BMExpOurs}%
\method{}\textsubscript{EM} ($\lambda=0.6$) & \textbf{96} & 99 & \textbf{95} & 79 & \textbf{92.25} & Prototype & \textbf{98} & 99 & 89 & 79 & \textbf{91.25}\\
\bottomrule
\end{tabular*}
\vspace{-10pt}
\end{table*}

\paragraph{Merging with the source specified.}
To measure how well a merged policy retains its experts' skills, we supply the correct source branch for every task. Figure~\ref{fig:teaser} summarizes the comparison, and Table~\ref{tab:known_learned_400} gives the results by suite. With all methods using the correct branch, \method with EM achieves the highest mean success among merged policies at 92.25\%. We can also compare the merging rules with the execution mask held fixed. Using TM, \method reaches 92.00\% against 91.00\% for KnOTS, the strongest MergeVLA baseline. Thus the advantage of \method on LIBERO persists when both the branch and the mask are controlled.

\paragraph{Choice of execution mask.}
On the same merged weights, TM selects individual weight entries, while EM selects the shared response along each input direction of the source expert. With the correct branch supplied, their mean success rates differ by just 0.25 percentage points in Table~\ref{tab:known_learned_400}. Table~\ref{tab:mask_storage} in Appendix~\ref{app:em-tm} gives the storage required by each mask for the same 383 matrices. Including its projected right factors, EM requires 96.71\% fewer stored elements per expert and preserves the rank bound of the shared update. The current double-precision factors occupy more bytes than the bit-packed TM masks.

\paragraph{Effect of branch selection.}
We next ask how much task success changes when the robot must identify the branch from its first observation and instruction. For KnOTS, mean success falls from 91.00\% with the source supplied to 64.00\% with the MergeVLA router. With prototype retrieval, \method achieves 91.25\% with EM and 91.00\% with TM, each one percentage point below its known-source result. EM has the highest mean success among merged policies, while TM performs best on Goal and Long-10 under autonomous selection. To isolate the contribution of the router for the EM configuration, we keep its merged weights, masks, and action heads fixed. Replacing the MergeVLA router with prototype retrieval raises task success from 47.75\% to 91.25\% (Appendix~\ref{app:em-tm}, Table~\ref{tab:libero_merge_results}).

To test whether the lead in Table~\ref{tab:known_learned_400} also holds when the baselines use our router, we train a prototype router for each merged policy. Table~\ref{tab:learned_router_control} in Appendix~\ref{app:em-tm} shows that all policies select the correct source. \method with EM still has the highest task success at 91.25\%, compared with 89.75\% for KnOTS, the strongest MergeVLA baseline under prototype retrieval. The advantage in task execution therefore persists when all policies identify the correct source. A separate evaluation with prototype retrieval yields 90.70\% success for \method (Appendix~\ref{app:em-tm}, Table~\ref{tab:counts}).

\subsection{Robustness on LIBERO-Plus}

\begin{table*}[t]
\centering
\caption{\textbf{LIBERO-Plus success rates under seven perturbations.} Group headings specify the router and execution mask. Both \method variants use the same prototype-retrieval procedure. Bold marks the best merged result in each column.}
\label{tab:libero_plus_results}
\small
\renewcommand{\arraystretch}{1.10}
\setlength{\tabcolsep}{2pt}
\begin{tabular*}{\textwidth}{@{\extracolsep{\fill}}lrrrrrrrr@{}}
\toprule
\textbf{Policy} & \textbf{Texture} & \textbf{Viewpoint} & \textbf{Language} & \textbf{Lighting} & \textbf{Layout} & \textbf{Initial state} & \textbf{Noise} & \textbf{Avg.}\\
\midrule
\multicolumn{9}{l}{\textit{Unmerged experts: known source}}\\
\BMExpShade{BMExpRef}%
Unmerged source & 84.00 & 72.13 & 80.86 & 87.61 & 70.30 & 44.93 & 80.44 & 74.32\\
\midrule
\multicolumn{9}{l}{\textit{Merged policies: MergeVLA router + TM}}\\
MergeVLA\textsubscript{TSV} & 42.54 & 45.48 & 42.30 & 58.35 & 39.49 & 21.62 & 45.73 & 42.21\\
MergeVLA\textsubscript{TA} & 55.27 & 54.02 & 49.21 & 65.71 & 42.59 & 25.31 & 54.02 & 49.45\\
MergeVLA\textsubscript{TIES} & 53.79 & 52.30 & 49.62 & 66.81 & 45.14 & 18.98 & 53.44 & 48.58\\
\midrule
\multicolumn{9}{l}{\textit{Merged policies: prototype router + TM}}\\
MergeVLA\textsubscript{TSV} & 64.3 & 57.5 & 65.3 & 75.6 & \textbf{65.1} & 29.9 & 62.2 & 60.0\\
MergeVLA\textsubscript{TA} & 70.9 & 60.6 & 69.7 & 77.2 & 65.0 & \textbf{33.4} & 66.9 & 63.4\\
MergeVLA\textsubscript{TIES} & 73.2 & 57.0 & 69.6 & 78.5 & 64.6 & 32.7 & 69.8 & 63.6\\
\BMExpShade{BMExpOurs}%
\method{}\textsubscript{TM} & 69.39 & 64.49 & 68.00 & \textbf{80.74} & 63.29 & 31.52 & 68.84 & 63.75\\
\midrule
\multicolumn{9}{l}{\textit{Merged policy: prototype router + EM}}\\
\BMExpShade{BMExpOurs}%
\method{}\textsubscript{EM} & \textbf{73.30} & \textbf{66.20} & \textbf{70.45} & 78.31 & 64.34 & 32.80 & \textbf{70.91} & \textbf{65.19}\\
\bottomrule
\end{tabular*}
\end{table*}

Table~\ref{tab:libero_plus_results} separates the original MergeVLA-router results from the additional prototype-router controls. With EM, \method achieves 65.19\% success. Equipping the MergeVLA baselines with our prototype-retrieval procedure improves their results, but the strongest baseline, TIES, reaches approximately 63.6\%. The advantage varies by perturbation: TSV performs best under layout changes, and TA performs best under changes in robot initial states.

To determine how much the execution mask contributes to robustness, we keep the merged weights, prototype router, and backbones used for retrieval fixed. Replacing TM with EM raises success from 63.75\% to 65.19\%. EM improves six of the seven categories, with the largest gain under texture changes. TM performs best under changes in lighting. EM achieves the highest success among merged policies and better preserves task execution than TM under environmental changes.

\subsection{Cross-Embodiment Merging on RoboTwin~2.0}

\begin{table}[t]
\centering
\caption{\textbf{Cross-embodiment merging on RoboTwin~2.0.} All three robots perform \emph{Place Container Plate}. Entries give success rates in percent; bold marks the best merged result in each column.}
\label{tab:robotwin_setting_a}
\small
\renewcommand{\arraystretch}{1.10}
\setlength{\tabcolsep}{3pt}
\begin{tabular*}{\columnwidth}{@{\extracolsep{\fill}}lrrrr@{}}
\toprule
\textbf{Policy} & \textbf{Aloha} & \textbf{ARX} & \textbf{Piper} & \textbf{Avg.}\\
\midrule
\BMExpShade{BMExpRef}%
Unmerged source & 48.94 & 62.00 & 86.00 & 65.65\\
\midrule
MergeVLA\textsubscript{TSV} & 18.00 & 0.00 & 22.00 & 13.33\\
MergeVLA\textsubscript{TA} & 40.00 & 12.00 & 26.00 & 26.00\\
MergeVLA\textsubscript{TIES} & \textbf{46.00} & \textbf{24.00} & 30.00 & 33.33\\
\midrule
\BMExpShade{BMExpOurs}%
\method{}\textsubscript{TM} & 36.00 & 10.00 & 46.00 & 30.67\\
\BMExpShade{BMExpOurs}%
\method{}\textsubscript{EM} & 42.00 & 14.00 & \textbf{64.00} & \textbf{40.00}\\
\bottomrule
\end{tabular*}
\vspace{-10pt}
\end{table}

The LIBERO experiments merge policies trained on different tasks for one robot. On RoboTwin~2.0, we hold the bimanual task \emph{Place Container Plate} fixed and merge policies trained on Aloha-Agilex, ARX-X5, and Piper. Following the cross-embodiment finding of MergeVLA~\cite{fu2026mergevla}, we retain the final two action blocks of each source policy to accommodate differences between the robots' action spaces. Appendix~\ref{app:robotwin-settings} gives the prototype configuration.

As Table~\ref{tab:robotwin_setting_a} shows, \method with EM achieves the highest mean success across embodiments at 40.00\%, ahead of TIES at 33.33\%. The advantage comes from Piper, where \method reaches 64.00\% compared with 30.00\% for TIES. TIES leads on Aloha and ARX. Within \method, replacing TM with EM improves success on each robot and raises the mean from 30.67\% to 40.00\%. Selecting responses in the source basis thus improves execution across all three embodiments on this shared task.

\subsection{Real-World Manipulation}
\label{sec:real_world}

\begin{figure*}[t]
    \centering
    \includegraphics[width=\textwidth]{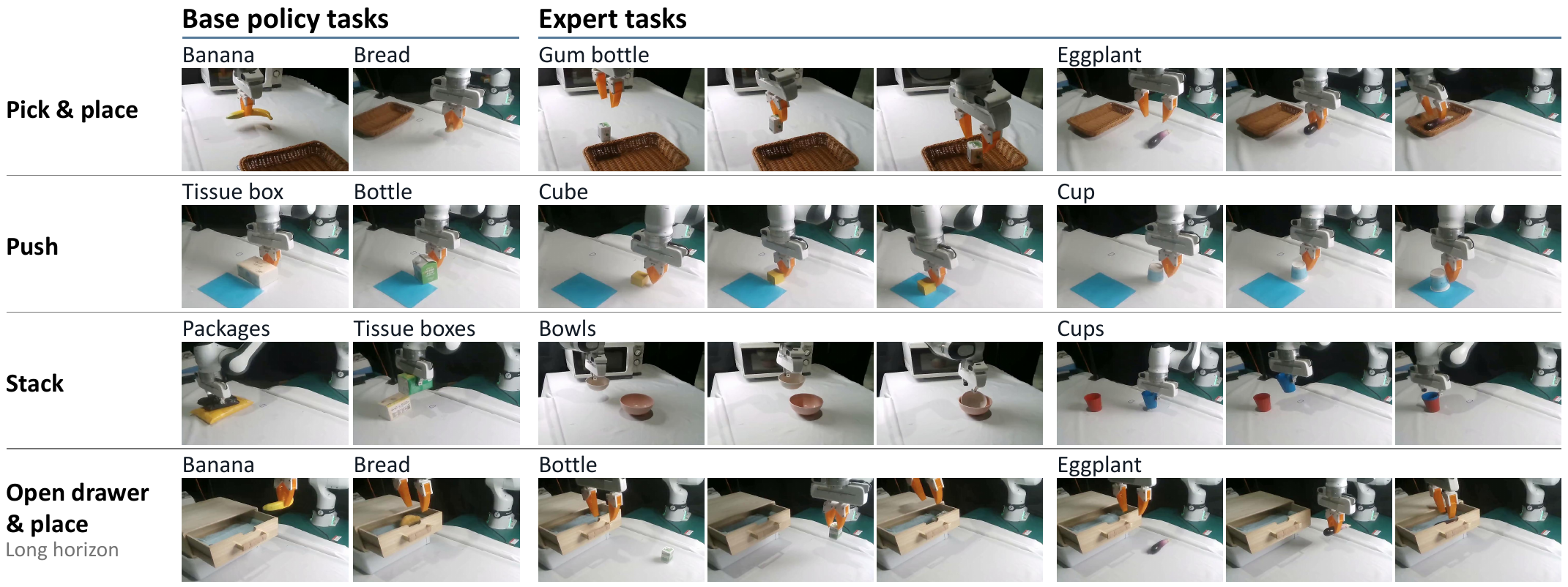}
    \caption{\textbf{Franka Research~3 training demonstrations.}
    One frame illustrates each of the eight tasks used to train the shared base policy.
    Three frames per task show the eight tasks used to train the four experts, in temporal order.
    The long-horizon drawer tasks require the robot to open the drawer before placing the target object inside.}
    \label{fig:real_world_tasks}
    \vspace{-10pt}
\end{figure*}

\paragraph{Shared base and experts.}
We jointly train the pretrained MergeVLA backbone~\cite{fu2026mergevla} and action network on eight Franka tasks, two per family. From the same base checkpoint, we adapt four experts, each on two new tasks shown in Fig.~\ref{fig:real_world_tasks}. The pick-and-place expert places an eggplant or a gum bottle in a basket. The drawer expert must first open the drawer, then grasp the same objects and place them inside. The pushing expert moves a cube or a cup. The stacking expert uses a different end effector to stack bowls or cups.

\paragraph{Execution and evaluation.}
We supply the correct branch to all methods and evaluate each policy in 20 physical trials per task. All methods merge the same four expert checkpoints. The Franka protocol in Appendix~\ref{app:franka-settings} gives the demonstration splits, training hyperparameters, checkpoints used for merging, and deployment inputs.

\begin{table*}[t]
\centering

\caption{\textbf{Real-world task success on Franka Research~3.} Every policy receives the correct branch. Entries give success rates in percent. Bold marks the best merged result in each column, including ties.}
\label{tab:franka_real_world}
\small
\renewcommand{\arraystretch}{1.08}
\setlength{\tabcolsep}{3pt}
\begin{tabular*}{\textwidth}{@{\extracolsep{\fill}}lrrrrrrrrr@{}}
\toprule
 & \multicolumn{2}{c}{\textbf{Pick and place}} & \multicolumn{2}{c}{\textbf{Push}} & \multicolumn{2}{c}{\textbf{Stack}} & \multicolumn{2}{c}{\textbf{Long-horizon drawer}} & \\
\cmidrule(lr){2-3}\cmidrule(lr){4-5}\cmidrule(lr){6-7}\cmidrule(lr){8-9}
\textbf{Policy} & \textbf{Eggplant} & \textbf{Gum bottle} & \textbf{Cube} & \textbf{Cup} & \textbf{Bowls} & \textbf{Cups} & \textbf{Gum bottle} & \textbf{Eggplant} & \textbf{Mean}\\
\midrule
\BMExpShade{BMExpRef}%
Unmerged expert & 100 & 90 & 90 & 100 & 85 & 90 & 60 & 20 & 79.38\\
\midrule
MergeVLA\textsubscript{TSV}  & \textbf{100} & 70 & 80 & 95 & 30 & 40 & 15 & 30 & 57.50\\
MergeVLA\textsubscript{TIES} & \textbf{100} & 85 & 90 & 90 & \textbf{70} & 80 & \textbf{30} & 20 & 70.63\\
MergeVLA\textsubscript{TA}   & \textbf{100} & 70 & \textbf{95} & 95 & 50 & \textbf{90} & 0 & 30 & 66.25\\
\midrule
\BMExpShade{BMExpOurs}%
\method{}\textsubscript{EM} & \textbf{100} & \textbf{90} & 90 & \textbf{100} & \textbf{70} & 80 & \textbf{30} & \textbf{40} & \textbf{75.00}\\
\bottomrule
\end{tabular*}
\vspace{-10pt}
\end{table*}

\paragraph{Results.}
Across the tasks in Table~\ref{tab:franka_real_world}, \method with EM achieves the highest mean success among merged policies at 75.00\%, compared with 70.63\% for TIES and 79.38\% for the unmerged experts. The merged policy matches the source experts on every pick-and-place and pushing task. With the alternate end effector, it achieves 70\% on bowl stacking and 80\% on cup stacking. On the long-horizon drawer tasks, merging raises success from 20\% to 40\% for the eggplant, while the source expert remains more successful with the gum bottle. The results show that a shared update can preserve the experts' pick-and-place and pushing skills on the physical robot, with more variable performance on stacking and multi-stage manipulation.

\subsection{Sensitivity to the Response Threshold}
\label{sec:threshold_sensitivity}

\begin{figure}[t]
    \centering
    \includegraphics[width=\linewidth]{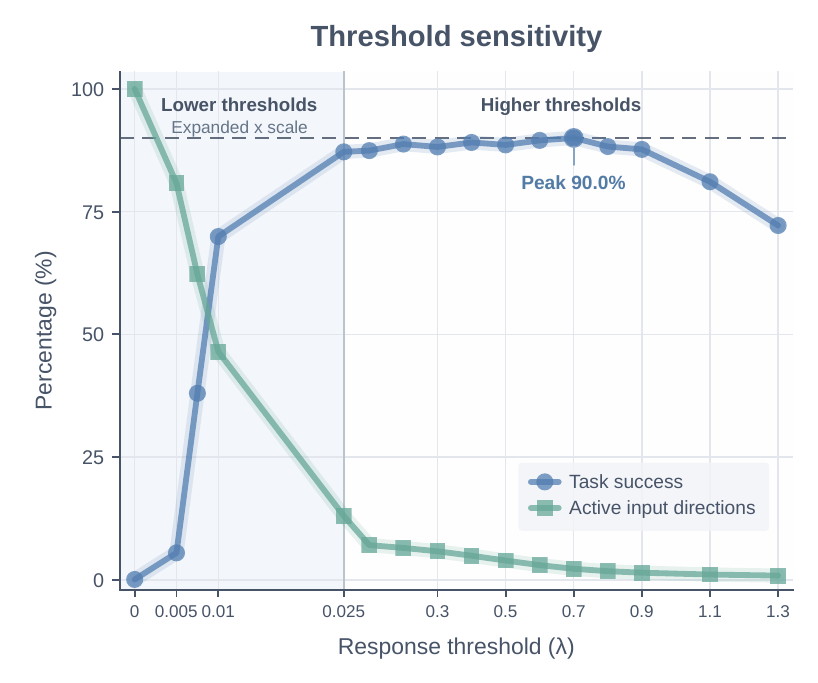}
    \caption{\textbf{Sensitivity of BasisMerge to the response threshold $\lambda$.}
    The solid line shows task success, and the dashed line shows the fraction of
    active source input directions at fixed $\rho=0.125$. The shaded region
    expands the horizontal scale up to $\lambda=0.025$. The diamond marks the
    highest measured success.}
    \label{fig:threshold_sensitivity}
\vspace{-14pt}
\end{figure}

\paragraph{Response threshold.}
Figure~\ref{fig:threshold_sensitivity} shows how the directional decision in Eq.~\eqref{eq:masked} affects closed-loop control. At $\lambda=0$, all measured directions are active and only 0.08\% of episodes succeed. Raising $\lambda$ to 0.025 retains 13.02\% of directions and lifts success to 87.17\%. Across the tested thresholds from 0.2 to 0.9, the active fraction continues to fall, from 6.50\% to 1.46\%, while success stays within 87.67--90.00\%. Our default $\lambda=0.6$ achieves 89.50\%, within 0.50 percentage points of the observed peak at $\lambda=0.7$. At $\lambda=1.3$, success falls to 72.17\%. The sweep thus identifies a range in which substantially different fractions of active source input directions yield similar task success, with poorer control at both extremes.

\par\endgroup
\section{Discussion and Conclusion}
\label{sec:conclusion}
We study how to merge a sequence of multi-task VLA policies adapted from a common base into a shared backbone with a fixed rank budget for each layer update. Each new merge can discard directions that earlier policies rely on, and the merged backbone can produce features that differ from those on which their action heads were trained. BasisMerge addresses these challenges using two reference bases. During merging, the dominant left and right singular subspaces of the accumulated update determine which historical responses to preserve. During execution, each source update's right singular vectors define the input directions on which the corresponding branch retains or suppresses shared responses according to their reconstruction costs. A prototype router selects a branch from the initial images and instruction. Across LIBERO, LIBERO-Plus, RoboTwin~2.0, and multi-task experiments on Franka Research~3, BasisMerge achieves the highest overall task success among the merging methods evaluated in each setting. These results support treating the preservation of historical responses and compatibility with source action heads as distinct objectives in continual VLA merging.

\paragraph{Limitations and Future Work.}
With the source branch supplied, the merged policy achieved higher success than the source expert on the LIBERO Long-10 suite with TM and on the Franka eggplant drawer task with EM (Tables~\ref{tab:known_learned_400} and~\ref{tab:franka_real_world}). One possible explanation is that merging makes shared skills such as grasping and placing more reliable, so fewer trials fail partway through a sequence. We will test this hypothesis by comparing the success of the merged and source policies at each stage from matched intermediate states.
Our evaluation covers tasks on which at least one source expert was trained. For tasks outside this repertoire, we will investigate when an existing branch can be used directly and when it requires task-specific adaptation.

\section*{LLM Usage Statement}
We used OpenAI's GPT to polish the manuscript and assist with writing code.
We independently developed the research idea and designed the experiments.
We made the final revisions to the manuscript ourselves.

\FloatBarrier
{
    \small
    \bibliographystyle{ieeenat_fullname}
    \bibliography{main}
}
\clearpage
\appendix
\section{Protected Singular Subspaces and Source Reconstruction}
\label{app:theory}

We analyze a single adapted layer at insertion $s$. For the merge, the reference matrix is the accumulated update $C^{(s-1)}$. Its leading left and right singular vectors determine the subspaces on which the new update $C^{(s)}$ must reproduce historical responses. For reconstruction of an execution branch, the reference matrix is the saved source update $T_i$. Its right singular vectors specify the input directions along which we measure the mismatch between $C^{(s)}$ and $T_i$. These two references give the preservation identities and the directional reconstruction loss derived below.

All updates share a base weight $W_0$ and the same input and output coordinates. The merge uses the effective LoRA update $D_s=(\alpha_s/r_s)B_sA_s$. The source reference used to build a branch is $T_i=W_i-W_0$, evaluated from the saved source and base weights. Rounding when saving the source weights can introduce small singular values beyond the nominal rank of its adapter.

\subsection{Responses Preserved by an Insertion}
\label{app:protected}

We prove the update and preservation identities in Eqs.~\eqref{eq:bankupdate} and~\eqref{eq:protected-responses}. Using the decomposition from Sec.~\ref{sec:consolidate}, the old free component satisfies $C_fV_p=0$ and $U_p^\top C_f=0$. Any feasible $Z$ in Eq.~\eqref{eq:residual-fit} obeys the same two constraints. Hence both $C_p+C_f$ and $C_p+Z$ act as $C_p$ on $\operatorname{span}(V_p)$, and both have the same output coordinates under $U_p^\top$. This establishes Eq.~\eqref{eq:protected-responses}. The identities concern the immediately preceding bank and carry forward any discrepancy it already has with an earlier source.

To find such a $Z$, write $Q_U=I-U_pU_p^\top$ and $Q_V=I-V_pV_p^\top$. The linear map $\mathcal P(X)=Q_UXQ_V$ is self-adjoint and idempotent in the Frobenius inner product. Its range comprises exactly the matrices obeying the two constraints. Of the target $Y=C_f+D_s$, the component in this range is $Y_\perp=\mathcal P(Y)=C_f+Q_UD_sQ_V$. The orthogonal decomposition gives
\begin{equation}
 \frob{Y-Z}^2
 = \frob{Y-Y_{\perp}}^2+\frob{Y_{\perp}-Z}^2 .
 \label{eq:app-consolidation-objective}
\end{equation}
The first term measures the part of the target excluded by protection and is constant over feasible $Z$. By the best low-rank approximation theorem, $Z^\star=\Top_{R-k}(Y_\perp)$ minimizes the second term, giving Eq.~\eqref{eq:bankupdate}. The nonzero left and right singular vectors of $Y_\perp$ lie in the respective complementary subspaces. Truncation therefore preserves feasibility, and $C^{(s)}$ has rank at most $R$. Ties at the truncation boundary admit multiple minimizers with the same residual error. If $k=R$, the free component is zero.

\subsection{Reconstruction in a Source Input Basis}
\label{app:binary}

To assess the merged weights for a particular source, fix $C=C^{(s)}$ and write $T=U\Sigma V^\top$ for the complete thin SVD of that source's update $T_i$. For a layer of size $m\times n$, the $p=\min(m,n)$ columns $v_j$ of $V$ give the candidate input directions. Along $v_j$, the source provides the target $Tv_j$ and the shared bank provides the response $Cv_j$ that the branch may use. Binary decisions $g_j$ specify the source projector $P=V\diag(g)V^\top$ and yield
\begin{equation}
 CP=\sum_{j=1}^p g_j (Cv_j)v_j^\top .
 \label{eq:app-projection-family}
\end{equation}
Each active direction contributes a matrix of rank at most one. For distinct directions $j$ and $k$, the Frobenius inner product of these matrices contains the factor $v_j^\top v_k=0$. Their contributions are therefore orthogonal even when $Cv_j$ and $Cv_k$ point in similar output directions.

Write $Q=I-VV^\top$ and define $d_j=\norm{Tv_j}_2^2$ and $e_j=\norm{(C-T)v_j}_2^2$. The residual acts as $T$ on the omitted input subspace and as $T-g_jC$ along $v_j$. Hence
\begin{equation}
 \frob{T-CP}^2
 =\frob{TQ}^2+\sum_{j=1}^{p}\big[(1-g_j)d_j+g_je_j\big].
 \label{eq:app-binary-objective}
\end{equation}
For the complete thin SVD, $TQ=0$. Equation~\eqref{eq:app-binary-objective} reduces the matrix fit to $p$ binary decisions. Retaining direction $j$ changes the loss by $e_j-d_j$. Retaining all directions with negative change and suppressing ties gives an exact minimizer in the stated projection family.

\paragraph{Effect of the response threshold.}
\label{app:lambda}
The objective in Eq.~\eqref{eq:direction-objective} assigns relative weight $\lambda^2$ to retained mismatch. Applying the same orthogonal decomposition replaces $g_je_j$ in Eq.~\eqref{eq:app-binary-objective} by $\lambda^2g_je_j$. Since $TQ=0$ for the complete thin SVD, this gives the sum in Eq.~\eqref{eq:direction-objective} and the binary minimizer in Eq.~\eqref{eq:masked}. At $\lambda=1$ the objective recovers the ordinary reconstruction error; the primary setting $\lambda=0.6$ discounts retained mismatch. For a direction with $e_j>0$, define its switching threshold $r_j=\sqrt{d_j/e_j}$. Raising $\lambda$ from $a$ to $b>a\ge0$ removes precisely the directions with $a<r_j\le b$. A direction with zero mismatch remains active for all finite thresholds if it has positive source energy, and is suppressed otherwise.

\begin{table}[t]
\centering
\caption{\textbf{Full response-threshold sweep for Fig.~\ref{fig:threshold_sensitivity}.} Success and the fraction of active source input directions are percentages. The protection fraction is fixed at $\rho=0.125$.}
\label{tab:direction_threshold}
\footnotesize
\setlength{\tabcolsep}{2pt}
\begin{tabular*}{\columnwidth}{@{\extracolsep{\fill}}rrr@{\hspace{0.8em}}rrr@{}}
\toprule
$\lambda$ & Success & Active & $\lambda$ & Success & Active\\
\cmidrule(r){1-3}\cmidrule(l){4-6}
0      & 0.08  & 100.0000 & 0.4 & 89.08 & 4.9181\\
0.005  & 5.50  & 80.7975  & 0.5 & 88.58 & 3.9296\\
0.0075 & 38.00 & 62.2326  & 0.6 & 89.50 & 2.9980\\
0.01   & 69.92 & 46.4809  & 0.7 & \textbf{90.00} & 2.2518\\
0.025  & 87.17 & 13.0218  & 0.8 & 88.25 & 1.7672\\
0.1    & 87.42 & 7.0695   & 0.9 & 87.67 & 1.4559\\
0.2    & 88.75 & 6.5009   & 1.1 & 81.08 & 1.0844\\
0.3    & 88.17 & 5.8140   & 1.3 & 72.17 & 0.8652\\
\bottomrule
\end{tabular*}
\end{table}

Table~\ref{tab:direction_threshold} reports the measurements plotted in Fig.~\ref{fig:threshold_sensitivity}. The selection rule makes the active fraction nonincreasing in $\lambda$. Task success also depends on the responses along the retained directions and on the inputs encountered during a rollout. At $\lambda=0$, every direction with positive source energy passes, even if its shared response differs substantially from the source response. This accounts for the all-active mask in the figure. As the threshold increases from 0.2 to 0.9, the active fraction drops from 6.5009\% to 1.4559\%, while the corresponding endpoint success rates are 88.75\% and 87.67\%.

\paragraph{Rank and energy of an execution branch.}
\label{app:bounds}
Right projection gives $\operatorname{col}(CP)\subseteq\operatorname{col}(C)$ and $\rank(CP)\leq\rank(C)$. Several retained directions can map to the same output direction. The orthogonality in Eq.~\eqref{eq:app-projection-family} yields
\begin{equation}
\begin{aligned}
 \frob{CP}^2 &= \sum_{j:g_j=1}\norm{Cv_j}_2^2,\\
 \frob{C-CP}^2 &= \frob{CQ}^2+\sum_{j:g_j=0}\norm{Cv_j}_2^2 .
\end{aligned}
\end{equation}
For a wide matrix ($m<n$), $V$ spans only $m$ input dimensions. Even with every listed direction active the branch update is $CVV^\top$. Since $TQ=0$, orthogonality gives $\frob{T-C}^2=\frob{T-CVV^\top}^2+\frob{CQ}^2$. The all-on and all-off masks are both feasible. The optimal squared reconstruction error at $\lambda=1$ is therefore bounded by $\min\{\frob{T-C}^2,\frob{T}^2\}$. This result bounds a weight-space error at one layer. The rollout evaluations in Sec.~\ref{sec:experiments} measure its downstream behavioral consequences.

\subsection{Factoring and Storing Low-Rank Updates}
\label{app:factors}

For an update $\gamma BA$, compute thin QR factorizations $B=Q_BR_B$ and $A^\top=Q_AR_A$. An SVD of the smaller matrix $\gamma R_BR_A^\top$ gives the singular values of the update. Multiplying its left and right factors by $Q_B$ and $Q_A$ recovers the corresponding singular vectors. We concatenate scaled factors for sums of low-rank updates and drop numerical zero components of the shared bank.

Given the consolidated factors $C=U_C\Sigma_CV_C^\top$, projection for source $i$ requires one additional right factor,
\begin{equation}
 R_i=P_iV_C,\qquad CP_i=U_C\Sigma_CR_i^\top.
 \label{eq:app-branch-factors}
\end{equation}
The source basis $V_i$ specifies how to construct $P_i$ from response errors. To store the projected update, it suffices to apply $P_i$ to the right factor $V_C$, as shown in Eq.~\eqref{eq:app-branch-factors}. The columns of $R_i$ can be nonorthogonal. Replacing $C$ changes the retention errors even when $T_i$ is fixed, so an execution branch is associated with a particular version of the bank. Source-specific storage also includes the private action layers and normalization statistics, alongside the retrieval memory.

\paragraph{Precision and basis choice.}
\label{app:basis}
We subtract source and base weights in single precision, compute the SVD, directional errors, and reconstructed updates in double precision, and add the updates to the base in single precision before conversion to the inference format. The mask considers every computed thin-SVD direction. Joint sign changes of a singular-vector pair preserve its projector. Within a repeated singular subspace, rotations can change the selected projector if the binary decisions differ across the block. We therefore use the saved source basis when constructing each branch.

\section{Construction of the Evaluated Policies}
\label{app:results}

\subsection{Source policies and module settings}
\label{app:construction}

For LIBERO, each source policy is adapted from the same pretrained model on the ten tasks of one suite. In order of insertion, the sources are Spatial (30k training steps), Object (20k), Goal (30k), and Long-10 (50k). Source training uses eight NVIDIA A100 GPUs and a global batch size of 16 per source. After the fourth insertion, we construct each branch from the final bank and the corresponding saved source update. Source weights remain frozen throughout branch construction and router training. For each evaluation condition in Table~\ref{tab:known_learned_400}, we run 10 episodes on each of the 40 LIBERO tasks, for a total of 400 episodes.

The spectral update covers 383 adapted matrices in the visual and language backbones and the vision-language projector. We reshape convolutional patch embeddings into matrices during consolidation and restore their kernel shapes before inference. The rank budget is 64 in the backbones and 128 in the cross-modal projector. With $\rho=0.125$, these budgets reserve up to eight and sixteen historical directions per matrix, respectively. The expert-direction mask (EM) uses $\lambda=0.6$ unless varied. The Task Arithmetic baseline uses the element-wise TALL mask (TM) with its original threshold of 0.6.

A projected backbone defines one element of a LIBERO execution branch. Action-query embeddings, proprioceptive projectors, and shared action layers are averaged across sources. Dispatch attaches the selected source's final residual block, terminal normalization and output layers, and normalization statistics. All ten tasks associated with that source use this same branch.

\paragraph{RoboTwin 2.0.}
\label{app:robotwin-settings}
The cross-embodiment evaluation uses the \textit{Place Container Plate} task with three bimanual platforms, Aloha-Agilex, ARX-X5, and Piper. We evaluate each merged policy in 50 trials per embodiment. The final two action blocks ($L-1$ and $L$) are source-specific in this configuration. We store 32 prototypes per embodiment, for a total of 96. The router uses the two highest-scoring prototypes across all three embodiments to select the branch. We detail the four-source LIBERO router below.

\paragraph{Franka Research~3.}
\label{app:franka-settings}
The eight base tasks use bananas and bread for placement in a basket or drawer, a tissue box and bottle for pushing, and packages and tissue boxes for stacking. We train all base parameters on 354 demonstrations and hold out 40 for validation. Base training uses AdamW for 100{,}000 steps, with a learning rate of $5\times10^{-5}$ and a batch size of 32. All four experts start from the 56{,}000-step base checkpoint. Across experts, we use 354 training and 41 validation demonstrations. We train each expert for 30{,}000 steps with AdamW, a learning rate of $2.5\times10^{-5}$, and a batch size of 32. We adapt the backbone with rank-64 LoRA and $\alpha=128$, and update the action queries, action head, and proprioceptive projector.

All methods merge the expert checkpoints from step 21{,}000 relative to the common 56{,}000-step base. \method processes the experts in the order pick-and-place, pushing, stacking, and drawer manipulation, using the rank budgets and EM threshold given above. TA, TIES, and TSV use TM with a threshold of 0.6. At deployment, the policy takes front and side RGB images, the instruction, and the robot state as input and predicts the next 32 actions.

\subsection{Execution Masks and Additional LIBERO Evaluations}
\label{app:em-tm}

\paragraph{Per-expert mask representation and storage.}
Table~\ref{tab:mask_storage} gives the per-expert cost for the same 383 LIBERO matrices at $\lambda=0.6$. For a matrix with $m$ output and $n$ input coordinates, TM stores $mn$ binary entries. EM stores one gate per candidate source direction and an $n\times r$ projected right factor, where $r$ is the rank of the shared update in that layer. Summing over the matrices gives 332,824 gates and 40,775,168 right-factor entries for EM, or 96.71\% fewer stored elements than TM. With eight bytes per right-factor entry and one byte per gate, EM occupies 311.41\,MiB per expert. TM packs eight gates per byte and occupies 149.14\,MiB. Both counts cover the tensors needed by one source at one threshold and exclude the shared weights, private heads, routing memory, and file metadata.

\paragraph{Independent known-source evaluation.}
We also compare the execution masks on a separate set of 1,600 standard LIBERO episodes per mask, with $\lambda=0.6$ and the source branch supplied throughout. EM completes 1,440 episodes and TM completes 1,432, yielding success rates of 90.00\% and 89.50\%, respectively.

\paragraph{Additional comparison with learned selection.}
To hold the selection protocol fixed, we train a separate prototype router for each MergeVLA baseline using 800 training demonstrations per method, keeping its merged weights, execution mask, and source heads fixed. Each router selects the matching suite in all 400 episodes. Table~\ref{tab:learned_router_control} compares task success under this protocol. The \method row repeats the learned-selection result from Table~\ref{tab:known_learned_400}.

\begin{table}[t]
\centering
\caption{\textbf{LIBERO task success (\%) with learned selection for every policy.} Each suite contains 100 episodes. Bold marks column maxima, including ties.}
\label{tab:learned_router_control}
\small
\setlength{\tabcolsep}{2pt}
\begin{tabular*}{\columnwidth}{@{\extracolsep{\fill}}lrrrrr@{}}
\toprule
Policy & Spatial & Object & Goal & Long-10 & Mean\\
\midrule
MergeVLA\textsubscript{TA} & 97 & 99 & 90 & 70 & 89.00\\
MergeVLA\textsubscript{TIES} & 91 & 99 & 89 & 62 & 85.25\\
MergeVLA\textsubscript{TSV} & 84 & 99 & 89 & 69 & 85.25\\
MergeVLA\textsubscript{KnOTS} & 94 & \textbf{100} & \textbf{92} & 73 & 89.75\\
MergeVLA\textsubscript{EMR} & 52 & 99 & 79 & 63 & 73.25\\
\midrule
\method{}\textsubscript{EM} & \textbf{98} & 99 & 89 & \textbf{79} & \textbf{91.25}\\
\bottomrule
\end{tabular*}
\end{table}

\paragraph{Diagnostic with the MergeVLA test-time task router.}
Table~\ref{tab:libero_merge_results} reports a supplementary diagnostic in which MergeVLA's training-free test-time task router selects a branch for every merged policy, including \method. Let $S$ count task successes and $R_c$ count correct source selections. For the default EM configuration, the router identifies the source in 215 of 400 episodes and the policy completes 191 of 400 tasks. The resulting ratio is $100S/R_c=88.84\%$, while task success is 47.75\%. Estimating task success conditional on correct selection would require the number of episodes in which both events occurred. The available aggregate counts do not provide this intersection.

\begin{table*}[t]
\centering
\definecolor{BMExpRef}{HTML}{EEEEEE}
\definecolor{BMExpOurs}{HTML}{E8F3FC}
\makeatletter
\newcommand{\BMExpShade}[1]{%
  \rlap{\color{#1}%
    \vrule width\linewidth height\ht\@arstrutbox depth\dp\@arstrutbox}%
}
\makeatother
\caption{\textbf{Routing-normalized LIBERO results with the MergeVLA test-time task router.} For merged policies, suite and pooled entries report $100S/R_c$. The pooled column uses counts summed over all four suites. The gray reference reports ordinary task success without a router. Bold marks the highest ratio among merged policies in each column.}
\label{tab:libero_merge_results}
\small
\renewcommand{\arraystretch}{1.10}
\setlength{\tabcolsep}{4pt}
\begin{tabular*}{\textwidth}{@{\extracolsep{\fill}}lrrrrrr@{}}
\toprule
\textbf{Policy} & \textbf{Spatial} & \textbf{Object} & \textbf{Goal} & \textbf{Long-10} & $S/R_c$ & \textbf{Pooled}\\
\midrule
\BMExpShade{BMExpRef}%
Unmerged source (no router) & 98.00 & 99.00 & 93.00 & 80.00 & --- & 92.50\\
\midrule
MergeVLA\textsubscript{TA} & 96.00 & 99.00 & 93.10 & 69.86 & 252/281 & 89.68\\
MergeVLA\textsubscript{EMR} & 52.94 & 99.00 & 70.37 & 67.95 & 180/222 & 81.08\\
MergeVLA\textsubscript{TSV} & 86.27 & 99.00 & 86.00 & 70.59 & 234/269 & 86.99\\
MergeVLA\textsubscript{TIES} & 94.44 & 98.92 & 89.80 & 66.67 & 245/283 & 86.57\\
MergeVLA\textsubscript{KnOTS} & 94.00 & \textbf{100.00} & 93.10 & 74.32 & 256/282 & 90.78\\
\midrule
\BMExpShade{BMExpOurs}%
\method{}\textsubscript{TM} & 97.06 & 98.00 & 91.30 & \textbf{82.43} & 234/254 & \textbf{92.13}\\
\BMExpShade{BMExpOurs}%
\method{}\textsubscript{EM} ($\lambda=0.4$) & 92.31 & \textbf{100.00} & 96.00 & 76.19 & 189/211 & 89.57\\
\BMExpShade{BMExpOurs}%
\method{}\textsubscript{EM} ($\lambda=0.6$) & \textbf{100.00} & 98.88 & \textbf{96.15} & 73.81 & 191/215 & 88.84\\
\bottomrule
\end{tabular*}
\end{table*}

\paragraph{Separate 2,000-episode evaluation.}
Table~\ref{tab:counts} gives success counts from 50 episodes per task, or 500 per suite. The selection condition is stated in each row. For \method with EM, learned retrieval identifies the correct source in all 2,000 episodes. Of these, 1,814 succeed and 186 fail despite using the matching branch. The standard baselines in this evaluation use known-source selection. These are endpoint measurements after all four source policies have been merged, rather than additional episodes pooled into the 400-episode results.

\begin{table*}[t]
\centering
\caption{\textbf{Raw LIBERO success counts over 2,000 episodes.} Each suite contains 500 episodes. The standard baselines use known-source selection; \method with EM uses learned retrieval. Selection conditions remain explicit and are not interchangeable.}
\label{tab:counts}
\small
\begin{tabular}{@{}llrrrrrr@{}}
\toprule
Merge method & Selector & Spatial & Object & Goal & Long-10 & Total & Success (\%)\\
\midrule
TA + TM & Known & 462 & 496 & 474 & 356 & 1,788 & 89.40\\
KnOTS + TM & Known & 461 & 496 & 468 & 351 & 1,776 & 88.80\\
TSV + TM & Known & 410 & 495 & 452 & 324 & 1,681 & 84.05\\
TIES + TM & Known & 454 & 495 & 482 & 310 & 1,741 & 87.05\\
EMR & Known & 257 & 493 & 399 & 307 & 1,456 & 72.80\\
\midrule
\method{} + EM & Learned & 468 & 495 & 461 & 390 & 1,814 & 90.70\\
\bottomrule
\end{tabular}
\end{table*}

\paragraph{Rollouts.}
Table~\ref{tab:eval-protocol} gives the LIBERO and LIBERO-Plus rollout settings. We allow 220, 280, 300, and 520 action steps for Spatial, Object, Goal, and Long-10. All candidates receive the same observation after settling. The robot retains the selected branch throughout the episode and conditions subsequent action chunks on fresh observations. Known-source selection dispatches the source policy associated with the task's suite. Learned selection uses images and the instruction.

\begin{table}[t]
\centering
\caption{Observation and action settings for LIBERO and LIBERO-Plus.}
\label{tab:eval-protocol}
\small
\begin{tabular}{@{}ll@{}}
\toprule
Setting & Value\\
\midrule
Cameras & Full scene and wrist\\
Render / policy image & $256^2$ / $224^2$, center crop\\
Robot state & 8 dimensions\\
Action chunk & 8 steps, 7 dimensions\\
Settling period & 10 steps\\
Evaluation / environment seed & 7 / 0\\
LIBERO-Plus initialization & Index 0 per variant\\
\bottomrule
\end{tabular}
\end{table}

\begin{table}[t]
\centering
\caption{\textbf{Storage per LIBERO expert for TM and EM.} We count the binary gates and projected right-factor entries across 383 matrices for a single response threshold.}
\label{tab:mask_storage}
\small
\setlength{\tabcolsep}{2pt}
\begin{tabular*}{\columnwidth}{@{\extracolsep{\fill}}lrr@{}}
\toprule
 & \textbf{TM} & \textbf{EM}\\
\midrule
Binary gates & 1,251,067,392 & 332,824\\
Right-factor entries & 0 & 40,775,168\\
Total stored elements & 1,251,067,392 & 41,107,992\\
Tensor storage in MiB & 149.14 & 311.41\\
\bottomrule
\end{tabular*}
\end{table}

\subsection{LIBERO-Plus Evaluation and Execution-Mask Control}
\label{app:plus-protocol}

The 10,030 LIBERO-Plus variants are perturbations of the 40 base tasks. We evaluate the frozen system once per variant using its supplied command and initial-state index zero. The variations cover background textures, camera viewpoints, language, lighting, object layout, robot initial states, and sensor noise. Table~\ref{tab:plus_variant_counts} lists the number of variants in each suite--category group. Write $r_{u,c}$ for the percentage of successful episodes in suite $u$ and perturbation category $c$. Using unrounded rates, the category and overall scores are
\begin{equation}
 S_c=\tfrac14\sum_{u=1}^4 r_{u,c},
 \qquad S_{\rm macro}=\tfrac17\sum_{c=1}^7 S_c .
 \label{eq:plus-macro}
\end{equation}
All LIBERO-Plus comparisons in the main paper use this equal weighting of suites and categories. It gives 65.19\% for \method with EM and 63.75\% with TM. The additional prototype-router baselines report category scores to one decimal place; applying the same seven-category average gives approximately 60.0\% for TSV, 63.4\% for TA, and 63.6\% for TIES. Their averages are therefore marked as recomputed from rounded category scores in Table~\ref{tab:libero_plus_results}. The category counts in Table~\ref{tab:plus_variant_counts} describe evaluation coverage and do not supply weights for Eq.~\eqref{eq:plus-macro}.

\begin{table}[t]
\centering
\caption{\textbf{LIBERO-Plus evaluation variants by suite and perturbation.} Each variant is evaluated once. S1--S7 follow the category order in Table~\ref{tab:libero_plus_results}. Counts describe coverage; the reported macro average weights suites and categories equally.}
\label{tab:plus_variant_counts}
\small
\setlength{\tabcolsep}{2pt}
\begin{tabular*}{\columnwidth}{@{\extracolsep{\fill}}lrrrrr@{}}
\toprule
Category & Spatial & Object & Goal & Long-10 & Total\\
\midrule
S1: Texture & 258 & 248 & 281 & 289 & 1,076\\
S2: Viewpoint & 376 & 396 & 408 & 419 & 1,599\\
S3: Language & 390 & 354 & 410 & 383 & 1,537\\
S4: Lighting & 292 & 297 & 279 & 274 & 1,142\\
S5: Layout & 385 & 403 & 425 & 312 & 1,525\\
S6: Initial state & 350 & 398 & 409 & 393 & 1,550\\
S7: Noise & 351 & 422 & 379 & 449 & 1,601\\
\midrule
Total & 2,402 & 2,518 & 2,591 & 2,519 & 10,030\\
\bottomrule
\end{tabular*}
\end{table}

\paragraph{Execution-mask control.}
\label{app:tall-dispatch}
Both mask configurations obtain their routing features from the same source-projected candidate VLMs. Once the router chooses an index, the TM control applies the element-wise mask to the executing VLM and uses the associated action layers and statistics. This design holds the retrieval function fixed while changing how the selected VLM applies the accumulated weight update. With separately rendered observations, the selected source differs on one Goal variant across the two runs. Source agreement totals 9,798/10,030 for EM and 9,797/10,030 for TM. EM gives higher success in six of the seven perturbation categories. Under lighting changes, TM reaches 80.74\% and EM reaches 78.31\%.

The robustness evaluation uses PyTorch 2.2.0, Transformers 4.48.3, TensorFlow 2.15.0, MuJoCo 3.2.3, robosuite 1.4.1, and NumPy 1.26.4 with the official task assets and catalog.

\section{Retrieval for the Merged LIBERO Policy}
\label{app:router}

After the final LIBERO insertion, we construct the four projected branches and train a selector on their frozen features. A source label identifies the policy providing a demonstration and thus the pair of projected backbone and action layers that retrieval should select. The ten tasks served by each source share that label.

\subsection{Features and attention readout}
\label{app:router-features}
\label{app:router-readout}

Each projected VLM processes the initial full-scene image, wrist image, and language instruction. Adaptive average pooling of its final-layer features gives 16 action-query tokens and 32 visual tokens, all of width 896. Let $Z_i\in\mathbb R^{48\times896}$ be the resulting token sequence for source $i$. The eight-dimensional robot state enters the proprioceptive action path. We extract candidate features before action decoding, cache them in half precision, and train the readouts in single precision.

The candidate's linear projection gives $X_i=Z_i W_i^x+\mathbf1(b_i^x)^\top$ with feature dimension $d=256$. Four learned queries form the rows of $M_i\in\mathbb R^{4\times d}$. They attend across the 48 observed tokens,
\begin{equation}
 H_i=M_i+\operatorname{softmax}\!\left(
 \frac{M_iX_i^\top}{\sqrt d}\right)X_i .
 \label{eq:app-readout-attention}
\end{equation}
A learned vector $u_i$ then weights the four readout states. With $\nu(v)=v/\norm{v}_2$, the pooled query is
\begin{equation}
 \begin{aligned}
 a_i&=\operatorname{softmax}(H_i u_i/\sqrt d),\\
 q_i&=\nu\!\left(W_i^q H_i^\top a_i+b_i^q\right).
 \end{aligned}
 \label{eq:app-query-pooling}
\end{equation}
Each candidate has its own projection, attention queries, pooling vector, and final query map. The VLM and action-policy weights remain frozen during readout learning.

\subsection{Demonstration split and prototype construction}
\label{app:router-data}
\label{app:router-training}

We use the first exported observation from 20 demonstrations for each of 40 LIBERO tasks in the \texttt{no\_noops} training split. Stratifying by instruction and splitting by trajectory with seed 7 gives 640 training and 160 validation observations, or 160/40 per source. The split evaluates new demonstrations of the same tasks. The original VLA source policies may have seen these demonstrations during adaptation.

We supervise the readouts with a temporary four-class classifier and cross-entropy. Readout training uses 30 epochs of AdamW, batch size 32, learning rate $10^{-3}$, weight decay $10^{-4}$, and gradient clipping at norm 1. After selecting the readout on validation data, we obtain 32 unit prototypes per source by spherical clustering with deterministic $k$-means++ initialization. For source $i$, only training observations labeled $i$ and encoded by its own readout contribute to its prototypes. The classifier supplies training supervision, and the 128 prototype--source pairs form the deployed memory.

\subsection{Similarity scores and model selection}
\label{app:router-memory}
\label{app:router-checkpoint}

Let prototype $j$ have unit key $p_j$ and fixed source label $\eta_j$, with score $s_j$ as in Eq.~\eqref{eq:source-retrieval}. Let $\mathcal N=\mathcal N_2$ denote the global top two prototypes. The normalized implementation of the same selection rule is
\begin{equation}
 \begin{aligned}
 w_j &= \frac{\exp(s_j)}{\sum_{l\in\mathcal N}\exp(s_l)},\\
 \hat\imath &= \argmax_i \sum_{j\in\mathcal N}w_j\ind[\eta_j=i].
 \end{aligned}
 \label{eq:app-sparse-dispatch}
\end{equation}
With distinct scores the winner has the identity of the best-scoring prototype. If both retrieved keys have the same label they agree, and otherwise the higher score receives the larger of the two weights.

During validation we also tested query alignments $A_i$, additive key residuals $\delta_j$, and a learned temperature. The adapted score replaces $q_i$ by $\nu(A_iq_i)$ and $p_j$ by $\nu(p_j+\delta_j)$. The source logit for refinement is $\log\sum_{j:\eta_j=i}\exp(s_j)-\log 32$. We trained these parameters with source cross-entropy and two mean-square penalties, each weighted by $10^{-4}$, on $A_i-I$ and $\delta_j$. The optimization used Adam for 50 epochs with learning rate $10^{-3}$, batch size 32, and gradient clipping at norm 1. Validation first compared balanced accuracy and then dense cross-entropy. This criterion selected the initial alignment and keys after readout training and clustering, giving $A_i=I$, $\delta_j=0$, and $\tau\approx0.1$. This state matched the source label on all 640 training and 160 validation observations. Including the temporary classifier, the router contains 1,482,757 parameters, of which 294,913 are allocated to optional refinement.

\subsection{Execution cost}
\label{app:router-cost}

The evaluated LIBERO implementation materializes four candidate VLMs. At reset, it extracts features from all four and selects a source. The selected policy then runs once more to produce the first action chunk, for five backbone forwards in total. Later predictions use the cached identity and run one branch. The TM control computes and discards the initial projected-branch output before running its selected TM branch. It requires one additional forward and materializes both sets of branches. A fixed rank budget bounds each shared matrix update. Total inference memory also depends on the source-specific factors, action layers, feature passes, and retrieval memory. The reported evaluation measures policy success. Wall-clock latency and resident memory remain to be measured.

\end{document}